\documentclass[letterpaper]{article} 
\usepackage{aaai2027}  
\usepackage[hyphens]{url}  
\usepackage{graphicx} 
\usepackage{natbib}  
\usepackage{caption} 
\usepackage{booktabs}
\usepackage{multirow}
\usepackage{xcolor}
\usepackage{amsmath}
\usepackage{amssymb}
\usepackage{pifont}
\newcommand{\cmark}{\ding{51}}

\graphicspath{{Figures/}{./}}

\title{AR-ReasonSeg: Reasoning over Anatomical Relations for Joint Segmentation of Lesions and Associated Structures}

\author{
    Ziqian Wang\textsuperscript{\rm 1},
    Chaoqun Wang\textsuperscript{\rm 1}\thanks{Corresponding author.},
    Shiyu Deng\textsuperscript{\rm 2},
    Zhen Deng\textsuperscript{\rm 3}
}
\affiliations{
    \textsuperscript{\rm 1}School of Artificial Intelligence, South China Normal University, Guangzhou 510665, China\\
    \textsuperscript{\rm 2}School of Computer Science and Technology, Guangdong University of Technology, Guangzhou 510665, China\\
    \textsuperscript{\rm 3}Department of Neurology, Nanfang Hospital, Southern Medicinal University, Guangzhou 510515, China\\
    2025024769@scnu.edu.cn, cq23@scnu.edu.cn, sydeng@gdut.edu.cn, dengzhencn83@smu.edu.cn
}
\begin{document}

\maketitle
\begin{abstract}
Accurate radiological assessment requires understanding not only lesions but also their clinically associated anatomical structures. However, existing medical segmentation and grounding methods are insufficient in clinical scenarios that require explicit modeling of lesion-structure relations. To bridge this gap, we introduce Anatomical Relation-Constrained Lesion-Structure Segmentation (AR-LSS), a novel task that requires jointly identifying and segmenting a primary lesion and its associated structure while inferring their anatomical relation. To address this challenge, we propose AR-ReasonSeg, a unified framework for anatomically grounded lesion-structure segmentation. Specifically, it infers clinically coherent lesion-structure relations and generates target-specific spatial prompts, which a frozen promptable segmentation model subsequently converts into accurate masks. To optimize anatomical relation reasoning and target-specific spatial
prompt generation, we introduce Anatomical Relation-Spatial Alignment
GRPO (ARSA-GRPO), thereby enabling clinically coherent relation
prediction and accurate dual-target localization.
Specifically, ARSA-GRPO employs clinically graded relation rewards and
spatial feedback over both targets, while a complementary difficulty-aware
resampling strategy prioritizes challenging lesion-structure interactions
to reduce bias toward easy cases and improve robustness on difficult cases. To support this task, we construct AR-LSS-9K, the first benchmark
designed for AR-LSS, enabling training and evaluation of anatomical
reasoning and dense segmentation. Extensive experiments demonstrate that AR-ReasonSeg consistently outperforms state-of-the-art medical reasoning and segmentation methods, establishing a strong benchmark for anatomically grounded medical image understanding. Code: \url{https://github.com/wwlinzi/AR-ReasonSeg}.
\end{abstract}

\section{Introduction}

\begin{figure}[t]
    \centering
    \includegraphics[width=\columnwidth]{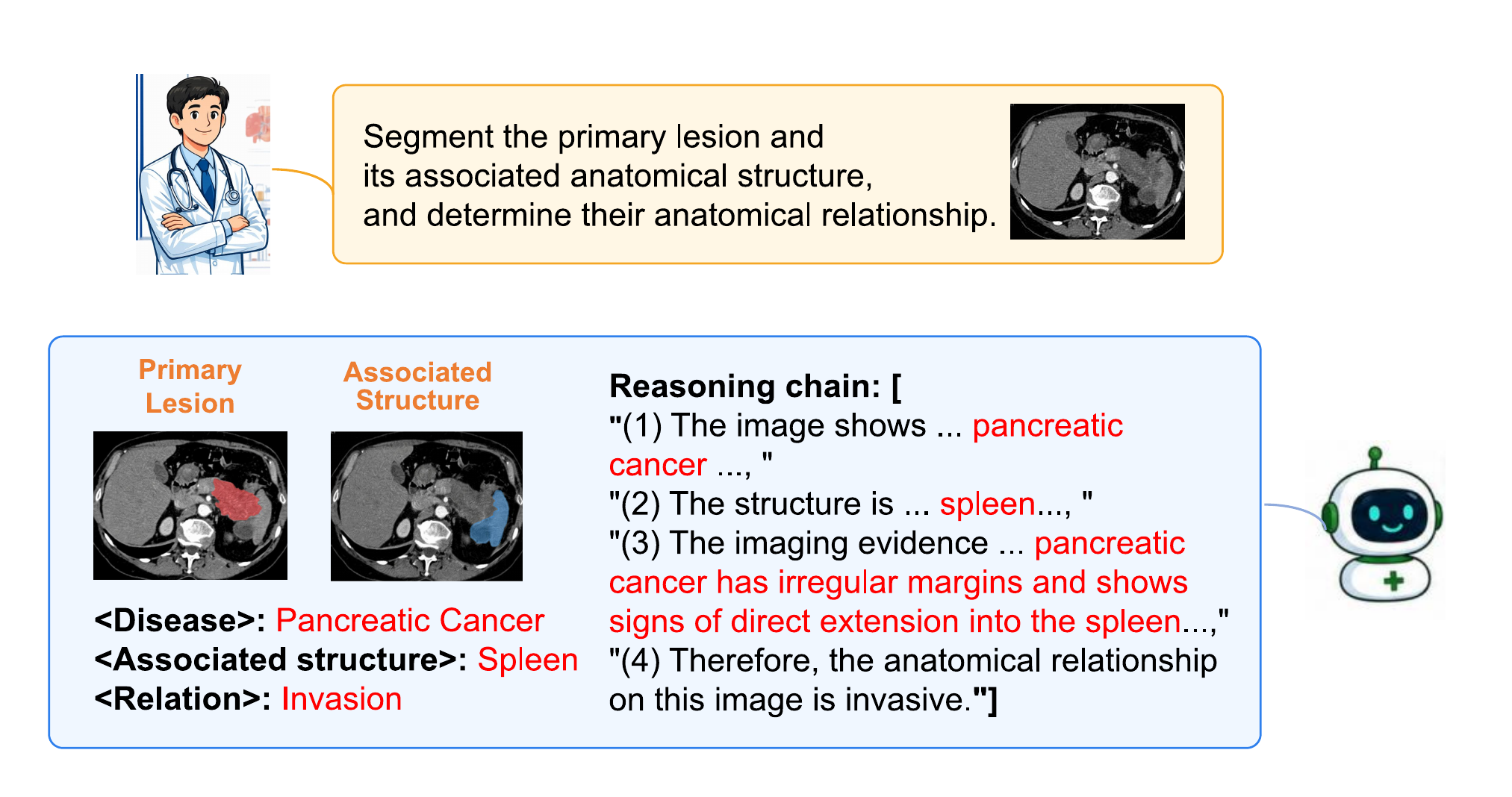}
 \caption{Given a medical image and clinical query, AR-LSS
task requires a model to jointly segment the primary lesion and
its associated anatomical structure, infer their anatomical
relation, and provide supporting reasoning.}
    \label{fig:ar_mls_task}
\end{figure}

Accurate radiological diagnosis depends not only on identifying
the presence and location of a lesion, but also on understanding
how it interacts with surrounding anatomical structures. For
example, a pancreatic tumor that merely contacts a vessel and
one that invades the vessel may exhibit similar coarse appearance,
yet lead to substantially different staging and surgical
decisions~\cite{song2026sim4seg}. Jointly modeling the primary
lesion, its associated anatomical structure, and their
anatomical relationship is therefore essential for clinically
meaningful interpretation~\cite{huang2025medplib,yan2026medreasoner}.

Existing medical image analysis methods only partially address
this need. Segmentation and grounding approaches
~\cite{lai2024lisa,huang2025medplib,yan2026medreasoner}
typically localize predefined or explicitly queried targets and
mainly focus on a single target. Medical multimodal large
language models~\cite{huang2025medplib,tong2025medisee,
song2026sim4seg,yan2026medreasoner} provide high-level
diagnostic reasoning but lack precise joint grounding of
lesion-structure interactions. Existing methods therefore mainly answer the question
\emph{``Where is the specified target?''} while leaving a more
clinically relevant question unresolved: \emph{``Which anatomical
structure should be examined together with the lesion, and how
do they interact?''}

To formalize this clinical need, we introduce
a novel Anatomical Relation-Constrained Lesion-Structure
Segmentation (AR-LSS) task. As shown in
Fig.~\ref{fig:ar_mls_task}, given a medical image and a clinical
query, AR-LSS requires a model to: (1) identify the primary
lesion, its associated anatomical structure, and their anatomical
relation; (2) generate accurate pixel-level masks for the primary
lesion and the associated structure; (3) produce a structured
reasoning chain that explains the visual and anatomical evidence
supporting the predicted relation. This unified formulation
supports clinically meaningful interpretation for diagnosis and treatment.

To address this task, we propose AR-ReasonSeg, an anatomical
relation-guided framework that decomposes the task into
high-level lesion-structure reasoning and fine-grained mask
generation. The former requires semantic and anatomical understanding to identify the clinically associated structure and
infer its relation to the primary lesion, whereas the latter
requires precise spatial perception for pixel-level boundary
delineation. Accordingly, Relation-aware Reasoning Module (RRM) establishes
the clinically relevant lesion-structure association and generates
target-specific localization cues, which are converted into pixel-level
masks by frozen Prompt-conditioned Mask Generation Module (PMG). This design
translates anatomical reasoning into explicit spatial guidance
for joint segmentation without requiring the model to
directly learn dense mask generation.

Optimizing the relation-aware reasoner requires simultaneously
improving anatomical relation inference and lesion-structure
localization. We therefore introduce Anatomical
Relation-Spatial Alignment GRPO (ARSA-GRPO), which jointly
optimizes these two objectives through clinically graded relation
rewards and localization feedback for both the lesion and its
associated structure. We further introduce a
relation-spatial difficulty-aware resampling strategy that
prioritizes hard and under-represented interactions in policy
updates, reducing the dominance of easy cases and improving
robustness on challenging clinical examples.

To support systematic training and evaluation of the proposed
AR-LSS task, we construct
AR-LSS-9K, a dataset containing 9,125 CT and MRI cases
with joint lesion-structure annotations. For each medical image, AR-LSS-9K links
the semantic identities and anatomical relation of the
lesion-structure pair with pixel-level delineations and an
evidence-grounded structured reasoning chain. The benchmark covers ten anatomical
categories and five representative relation types, including
adjacent, invasion, compression, nourishing, and unrelated
interactions. On this challenging benchmark, AR-ReasonSeg achieves state-of-the-art performance in both
relation prediction and lesion-structure segmentation.

To summarize, our contributions are as follows:
\begin{itemize}
    \item We formulate Anatomical Relation-Constrained
    Lesion-Structure Segmentation (AR-LSS), a clinically motivated
    task for explicitly analyzing lesion-structure interactions
    to support diagnosis and treatment planning.

    \item We propose AR-ReasonSeg with
    Anatomical Relation-Spatial Alignment GRPO
    (ARSA-GRPO), which integrates anatomical relation reasoning
    with joint lesion-structure localization and pixel-level
    segmentation.
    
    \item We construct AR-LSS-9K, a benchmark of 9,125
    cases with joint lesion-structure annotations, anatomical
    relation labels, and structured reasoning chains. Extensive
    experiments on AR-LSS-9K demonstrate the effectiveness of
    AR-ReasonSeg in anatomical relation prediction and joint
    lesion-structure segmentation.
\end{itemize}

\section{Related Work}
\subsection{Medical Image Segmentation}
Medical image segmentation has evolved from traditional
thresholding and active-contour methods to CNN and
Transformer-based architectures, including U-Net~\cite{ronneberger2015unet},
TransUNet~\cite{chen2021transunet}, and
Swin-UNet~\cite{cao2022swinunet}.
Although fully supervised models perform strongly, they are
usually trained for predefined datasets and target categories
and require retraining for new modalities, organs, or lesions.
Recently, promptable segmentation foundation models have
introduced a new paradigm for medical image
segmentation. MedSAM2~\cite{ma2025medsam2}
extends the Segment Anything framework to medical imaging and
generates masks from lightweight spatial prompts, including
bounding boxes and points. Its strong generalization enables it
to serve as a plug-and-play segmentation expert across diverse
medical imaging scenarios. By converting coarse spatial cues
into pixel-level masks without training a dataset-specific
decoder from scratch, MedSAM2 reduces annotation and training
costs.

\subsection{MLLMs for Medical Image Analysis}
Recent advances in multimodal large language models (MLLMs)
have improved medical image analysis through vision-language
alignment, medical knowledge adaptation, and specialized visual
encoders. Medical MLLMs have been widely studied for visual
question answering, diagnostic reasoning, report generation, and
instruction-based image understanding~\cite{li2023llavamed,chen2024huatuogptvision,lingshu2025}.
Although these methods show strong semantic reasoning, most
mainly produce image-level textual responses with limited support
for precise pixel-level grounding~\cite{yan2026medreasoner}.
Recent visual grounding methods connect MLLMs with promptable
segmentation models such as SAM, where the language model
predicts target names, boxes, points, or geometric prompts for
mask generation~\cite{lai2024lisa,chen2024sam4mllm,yan2026medreasoner}.
Reinforcement learning can improve structured reasoning and
spatial prediction through format, localization, and accuracy
rewards~\cite{liu2025segzero,zhu2026lens}.
However, existing approaches are predominantly designed for a
single specified target and rarely model anatomical interactions
between multiple related regions~\cite{lai2024lisa,huang2025medplib}.
In contrast, our work jointly grounds a primary lesion and its
associated anatomical structure, explicitly reasons about their
anatomical relation, and generates pixel-level masks for both
targets.

\section{AR-LSS Benchmark}
\begin{table}[t]
\centering
\setlength{\tabcolsep}{4.5pt}
\renewcommand{\arraystretch}{1.08}
\begingroup
\small
\begin{tabular*}{\columnwidth}{
@{\extracolsep{\fill}}lcccc
}
\toprule
Dataset
& Relation
& \# Samples
& \# Categories
& CoT \\
\midrule
SA-Med2D
& \ding{55}
& 20M
& --
& \ding{55} \\

BioMedParse
& \ding{55}
& 1.1M
& 3
& \ding{55} \\

AbdomenCT
& \ding{55}
& 1K
& 4
& \ding{55} \\

MeCoVQA
& \ding{55}
& 100K
& --
& \ding{55} \\

U-MRG-14K
& \ding{55}
& 14K
& 15
& \ding{51} \\
\midrule
AR-LSS-9K
& \ding{51}
& 9K
& 10
& \ding{51} \\
\bottomrule
\end{tabular*}
\endgroup
\caption{Comparison of AR-LSS-9K with existing medical
vision-language and segmentation datasets. ``Relation''
indicates whether explicit anatomical relation labels between
the primary lesion and its associated anatomical structure are
provided. ``\# Categories'' denotes the number of high-level categories covered by each dataset.
``CoT'' indicates whether
structured reasoning chains are provided.}
\label{tab:dataset_comparison}
\end{table}
\subsection{Task Definition}
\label{sec:task_definition}

Anatomical Relation-Constrained Lesion-Structure Segmentation (AR-LSS) formalizes the clinical analysis of
lesion-structure interactions as a segmentation task.
Given a medical image \(I\) and a standardized clinical query
\(Q\): \emph{``Segment the primary lesion and its associated anatomical
structure, and determine their anatomical relationship.''}
The associated anatomical structure is not explicitly specified
in the query and must be inferred from the image based on its clinical relevance
to the primary lesion. AR-LSS therefore requires the
identification of the lesion and its associated anatomical
structure, prediction of their anatomical relation, and pixel-level
segmentation of the primary lesion and the associated anatomical
structure. We represent the task as:

\begin{equation}
\left(
\hat{\mathcal{C}},
\left\{
\hat{M}_{t}
\right\}_{t\in\{l,s\}},
\mathcal{T}
\right)
=
\Phi_{\mathrm{AR}}(I,Q),
\label{eq:task_definition}
\end{equation}

\noindent where \(l\) and \(s\) denote the primary lesion and its
associated anatomical structure, respectively. The normalized
lesion-structure-relation triplet is denoted by
\(\hat{\mathcal{C}}=
(\hat{c}_{l},\hat{c}_{s},\hat{r})\), where
\(\hat{c}_{l}\) and \(\hat{c}_{s}\) specify the predicted
categories of the primary lesion and the associated anatomical
structure, and \(\hat{r}\) denotes their predicted anatomical
relation. For each target \(t\in\{l,s\}\), \(\hat{M}_{t}\)
denotes its pixel-level mask. \(\mathcal{T}\) is a structured
reasoning trace that records the visual and anatomical evidence
used to identify the two targets and infer their interaction.

\subsection{AR-LSS-9K Benchmark Construction}
To support the proposed AR-LSS task, we construct
AR-LSS-9K, a multimodal medical imaging dataset designed
for anatomical relation reasoning and lesion-structure
segmentation. As summarized in
Table~\ref{tab:dataset_comparison}, unlike existing medical
imaging datasets that primarily focus on segmenting a single
predefined lesion or anatomical structure, or provide only
image-level diagnostic descriptions
~\cite{ye2023samed2d20m,zhao2025biomedparse,cheng2025imed,
yan2026medreasoner}, AR-LSS-9K provides unified case-level
supervision for anatomical relation reasoning and
lesion-structure segmentation. Each sample contains a medical
image, a standardized clinical query, case metadata, a normalized
lesion-structure-relation triplet, pixel-level masks of both
targets, and an evidence-grounded structured reasoning chain.
All samples use the standardized AR-LSS query \(Q\) defined in
the ``Task Definition'' subsection, ensuring a consistent instruction interface across the
dataset.

AR-LSS-9K comprises 9,125 samples covering two imaging
modalities (CT and MRI), ten primary-lesion anatomical categories
(liver, kidney, pancreas, heart, airway, lung, neuroanatomical
regions, spleen, artery, and gastrointestinal tract), and five
anatomical relation classes (adjacent, invasion, compression,
nourishing, and unrelated). The associated anatomical structures
are grouped into three broad morphological types: elongated tubular
structures, small nodular structures, and regional anatomical
structures. We hold out 1,000 samples as the test set and use the
remaining 8,125 samples for training. The dataset is constructed in three stages: Stage 1, case collection and metadata standardization; Stage 2, semi-automatic dual-target mask annotation with
expert verification; and Stage 3, structured
reasoning-chain generation with clinical review. Further construction details are provided in Appendix.

\begin{figure*}[t]
    \centering
    \includegraphics[width=\textwidth]{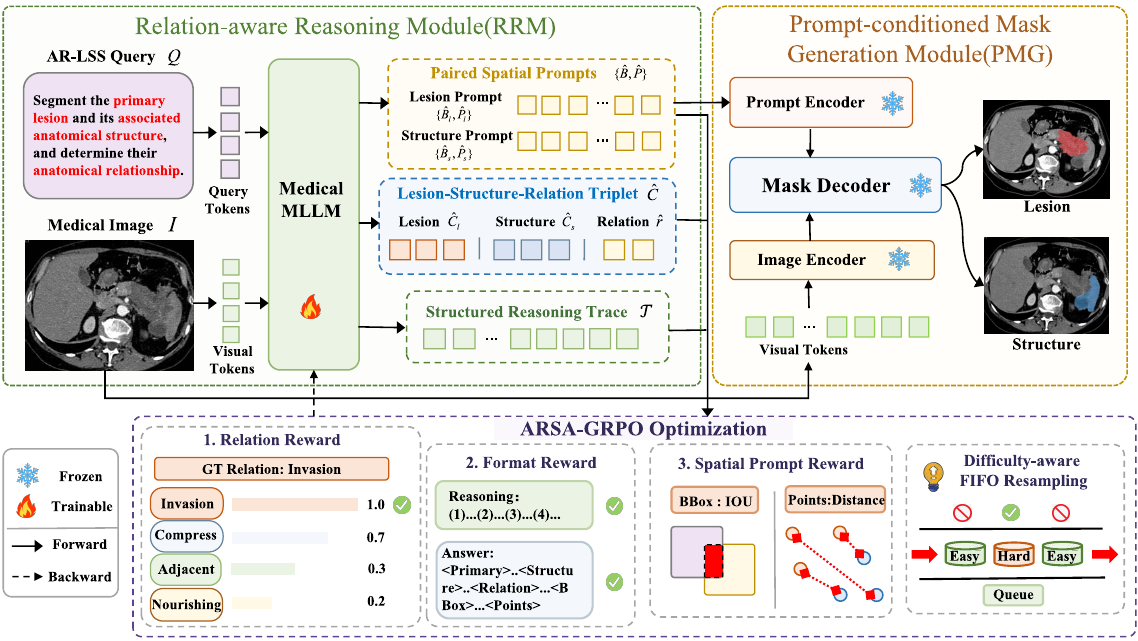}
    \caption{Overview of the proposed AR-ReasonSeg framework. RRM predicts anatomical relations and paired spatial prompts
for the primary lesion and its associated structure, while the frozen
PMG converts them into pixel-level masks. ARSA-GRPO optimizes RRM through relation-spatial feedback and difficulty-aware
sampling.}
    \label{fig:framework}
\end{figure*}

\section{AR-ReasonSeg}
\subsection{Model Architecture}
AR-LSS requires both semantic and anatomical understanding of
lesion-structure interactions and fine-grained spatial perception
for precise pixel-level segmentation. These two objectives impose
distinct modeling demands: anatomical relation inference relies
on high-level clinical reasoning, whereas accurate boundary
delineation requires detailed spatial perception. Accordingly, as
shown in Fig.~\ref{fig:framework}, AR-ReasonSeg decouples these
objectives through a Relation-aware Reasoning Module (RRM) and a
frozen Prompt-conditioned Mask Generation Module (PMG). Given a
medical image \(I\) and an AR-LSS query \(Q\), RRM identifies
the primary lesion and its associated anatomical structure, infers
their anatomical relation, and generates coarse spatial prompts for
both targets, while PMG converts these prompts into the
corresponding pixel-level masks.

\paragraph{Relation-aware Reasoning Module.}
RRM is instantiated with a medical VLM, \emph{i.e.},
HuatuoGPT-Vision-7B-Qwen2.5VL
~\cite{chen2024huatuogptvision,bai2025qwen25vl} in our
experiments. Given an image \(I\) and query \(Q\), RRM
predicts the normalized lesion-structure-relation triplet
\(\hat{\mathcal{C}}\) and a structured reasoning trace
\(\mathcal{T}\). To bridge high-level anatomical relation
reasoning and pixel-level mask generation, RRM further
produces coarse spatial prompts for each target, consisting of
one bounding box and three role-specific foreground points.
Specifically,
\(\hat{B}=\{\hat{B}_l,\hat{B}_s\}\) denotes the
predicted bounding boxes of the primary lesion and the associated
anatomical structure. For each target \(t\in\{l,s\}\), its
three-point prompt is denoted by
\(\hat{P}_t=\{\hat{p}^{\mathrm{core}}_t,
\hat{p}^{\mathrm{face}}_t,\hat{p}^{\mathrm{ext}}_t\}\), and
\(\hat{P}=\{\hat{P}_l,\hat{P}_s\}\) denotes the
point prompts for both targets. The bounding box captures the
overall spatial extent of the target, while the three coarse
foreground points provide complementary localization evidence.
The core point
\(\hat{p}^{\mathrm{core}}_t\) is placed at the interior location
farthest from the target boundary. The face
point \(\hat{p}^{\mathrm{face}}_t\) is placed inside the target
on the side closest to the other target, thereby emphasizing the
region where the two targets interact. The extent point
\(\hat{p}^{\mathrm{ext}}_t\) is located in another interior
region away from the core point to improve the spatial coverage
of the target. The detailed construction rules and corresponding
formulations are provided in
Appendix. These
points are coarse localization prompts rather than anatomical
landmarks. The resulting
localization cues are subsequently passed to PMG for
pixel-level mask generation.

To jointly improve anatomical relation prediction and
dual-target localization, we optimize RRM with
Anatomical Relation-Spatial Alignment GRPO
(ARSA-GRPO). The relation feedback distinguishes different
relation errors, while format validation encourages valid structured
outputs and spatial supervision promotes accurate localization of
both targets. We further devise a relation-spatial difficulty-aware
resampling strategy that prioritizes difficult and under-represented
anatomical interactions during subsequent GRPO updates.

\paragraph{Prompt-conditioned Mask Generation Module.}
We implement Prompt-conditioned Mask Generation Module (PMG) using
a frozen MedSAM2 model~\cite{ma2025medsam2}. Given the medical image $I$ and the spatial prompts
$\hat{B}$ and $\hat{P}$ generated by RRM, 
PMG produces the pixel-level masks
\(\hat{M}=\{\hat{M}_l,\hat{M}_s\}\)
for the primary lesion and its associated anatomical structure.
During ARSA-GRPO training, PMG remains frozen and only the
RRM is optimized. This preserves the pretrained promptable
segmentation capability of MedSAM2 and keeps the segmentation
backend fixed when optimizing the spatial prompts generated by
RRM.

\subsection{Anatomical Relation-Spatial Alignment GRPO}
\label{sec:arsa_grpo}
Optimizing AR-ReasonSeg for AR-LSS requires a strategy that jointly
improves anatomical relation reasoning and dual-target localization. We therefore introduce Anatomical Relation-Spatial Alignment GRPO (ARSA-GRPO), which combines clinically graded relation feedback, structured-format validation, and dual-target localization feedback with a relation-spatial difficulty-aware resampling strategy. ARSA-GRPO thereby enables clinically coherent relation prediction and accurate dual-target localization, while improving robustness on challenging cases.

\paragraph{Confusion-aware Relation Reward.}
This reward evaluates the anatomical relation predicted by the
RRM. If the relation reward were formulated as a binary signal, all incorrect predictions would receive the same score, regardless of their varying degrees of clinical similarity to the ground-truth relation. For example, when the
ground-truth relation is \emph{invasion}, predicting
\emph{compression} may be considered less severe than predicting
\emph{adjacent}, because the former still indicates a direct
pathological interaction between the two targets. We therefore
define a confusion-aware relation reward based on a relation
similarity matrix:
\begin{equation}
R_{\mathrm{rel}} = S(r^{*}, \hat{r}),
\end{equation}
where \(r^{*}\) and \(\hat{r}\) denote the ground-truth and
predicted anatomical relation labels, respectively. The
diagonal entries of \(S\) are set to \(1.0\), while its
off-diagonal entries are assigned according to predefined
clinical similarity levels that reflect the anatomical
interaction patterns of different relations. The complete
similarity matrix and its assignment criteria are provided in
Appendix. Consequently, clinically similar
confusions receive partial rewards, whereas contradictory
predictions receive lower rewards.

\paragraph{Spatial Localization Reward.}
This reward evaluates the localization accuracy of the bounding
box and three interior points generated by RRM for both the
primary lesion and its associated anatomical structure. For each
target \(t\in\{l,s\}\), the predicted localization consists of
a bounding box \(\hat{B}_t\) and three role-specific interior
points
\(\hat{P}_t=\{\hat{p}_{t}^{\mathrm{core}},
\hat{p}_{t}^{\mathrm{face}},
\hat{p}_{t}^{\mathrm{ext}}\}\).
The corresponding reference bounding box and role-specific
points \((B_t^{*},P_t^{*})\) are computed from the verified
target mask following the same role definitions and serve as
ground-truth localization targets for GRPO optimization.

For bounding-box localization, we use the IoU reward to measure
the spatial overlap between the predicted and reference boxes:
\begin{equation}
R_{\mathrm{box},t}
=
\frac{
\mathrm{Area}\left(\hat{B}_t \cap B_t^{*}\right)
}{
\mathrm{Area}\left(\hat{B}_t \cup B_t^{*}\right)
}.
\end{equation}

For point localization, we measure the coordinate consistency
between the predicted and reference points using a soft-distance
reward:
\begin{equation}
R_{\mathrm{point},t}
=
\frac{1}{3}
\sum_{k\in\mathcal{K}}
\exp
\left(
-\frac{
\left\|
\hat{p}_{t}^{k}-p_{t}^{k,*}
\right\|_1
}{
\sigma_p
}
\right),
\end{equation}
where
\(\mathcal{K}=\{\mathrm{core},\mathrm{face},\mathrm{ext}\}\).
The point coordinates are normalized to the image size, and
\(\sigma_p>0\) is a scale hyperparameter controlling the
tolerance to localization deviation. Each predicted point is
compared with the reference point assigned to the same role.

The spatial localization reward for target \(t\) is defined as:
\begin{equation}
R_{\mathrm{sp},t}
=
\lambda_b R_{\mathrm{box},t}
+
\lambda_p R_{\mathrm{point},t},
\end{equation}
where \(\lambda_b\) and \(\lambda_p\) are non-negative weighting
coefficients satisfying \(\lambda_b+\lambda_p=1\). The final
spatial localization reward is obtained by averaging the rewards
of the primary lesion and the associated structure:
\begin{equation}
R_{\mathrm{sp}}
=
\frac{1}{2}
\left(
R_{\mathrm{sp},l}
+
R_{\mathrm{sp},s}
\right).
\end{equation}

This reward encourages RRM to generate accurate bounding
boxes and role-specific interior points for both targets, thereby
improving the reliability of subsequent PMG-based pixel-level
mask generation.

\paragraph{Reasoning-Format Reward.}
This reward evaluates only whether RRM output follows the
predefined response format, without assessing its semantic
correctness. \(R_{\mathrm{reason}}\) checks whether the output
contains a complete four-step reasoning block in the required
order. \(R_{\mathrm{answer}}\) verifies whether the answer can
be parsed into a valid JSON object containing the required fields
for the lesion, structure, anatomical relation, bounding boxes,
and three-point prompts for both targets. Together,
\(R_{\mathrm{reason}}\) and \(R_{\mathrm{answer}}\) constitute
the final format reward \(R_{\mathrm{fmt}}\). Both components are
assigned discrete values in \([0,1]\) according to format
validity.

\paragraph{Overall Reward.}
ARSA-GRPO combines anatomical relation reasoning,
structured-output validity, and dual-target spatial grounding:
\begin{equation}
R_{\mathrm{total}}
=
\lambda_{\mathrm{rel}}R_{\mathrm{rel}}
+
\lambda_{\mathrm{fmt}}R_{\mathrm{fmt}}
+
\lambda_{\mathrm{sp}}R_{\mathrm{sp}}.
\end{equation}
The resulting reward is used to optimize only RRM,
while PMG remains frozen.

\paragraph{Relation-Spatial Difficulty-Aware Resampling.}
In AR-LSS, relation categories differ in frequency, while the
difficulty of individual cases changes as RRM is updated.
Uniform sampling may therefore provide insufficient policy
updates for difficult or under-represented anatomical
interactions. We maintain a fixed-length first-in-first-out
(FIFO) queue of recently evaluated samples. The FIFO mechanism
retains recent difficulty estimates and removes outdated ones,
preventing stale scores from affecting subsequent resampling.

\begin{table*}[t]
\centering

\begingroup
\small
\setlength{\tabcolsep}{3.8pt}
\renewcommand{\arraystretch}{1.06}

\begin{tabular*}{\textwidth}{
@{\extracolsep{\fill}}l cccc|ccc|ccc@{}
}
\toprule
\multirow{2}{*}{Method}
& \multicolumn{4}{c|}{Accuracy$\uparrow$}
& \multicolumn{3}{c|}{Segmentation (Dice$\uparrow$)}
& \multicolumn{3}{c}{Segmentation (IoU$\uparrow$)} \\
\cmidrule(lr){2-5}
\cmidrule(lr){6-8}
\cmidrule(lr){9-11}
&
Lesion & Structure & Relation & R-Acc
& Lesion & Structure & Pair
& Lesion & Structure & Pair \\
\midrule

Qwen2.5-VL-7B
& 70.6 & 56.2 & 52.9 & 43.1
& 47.63 & 37.18 & 41.53
& 31.53 & 23.07 & 26.42 \\

InternVL3-8B
& 61.1 & 45.8 & 40.2 & 30.6
& 36.82 & 27.41 & 31.09
& 22.84 & 16.10 & 18.62 \\

Lingshu-7B
& 67.6 & 52.9 & 49.6 & 39.8
& 43.48 & 33.82 & 37.66
& 28.16 & 20.65 & 23.52 \\

MedGemma-1.5-4B
& 64.8 & 50.1 & 47.1 & 37.4
& 41.27 & 31.49 & 35.40
& 26.32 & 18.95 & 21.78 \\

MedR1-2B
& 68.9 & 54.7 & 51.8 & 42.4
& 45.23 & 35.41 & 39.38
& 29.55 & 21.79 & 24.81 \\

HuatuoGPT-Vision-7B
& 78.1
& 66.8
& \underline{65.7}
& 54.8
& 50.92
& 40.46
& 44.88
& 34.71
& 25.93
& 29.45 \\

SegZero-7B
& 74.8
& 57.8
& 53.4
& 43.7
& 55.08
& 44.37
& 48.95
& 38.45
& 29.31
& 33.08\\

LENS-3B
& 72.3
& 58.9
& 47.5
& 39.4
& 50.36
& 38.42
& 43.21
& 34.01
& 24.10
& 27.89 \\

MedReasoner-7B
& \underline{79.8} & \underline{71.3} & 64.8 & \underline{58.1}
& \underline{59.74} & \underline{46.83} & \underline{51.74}
& \underline{45.21} & \underline{34.68} & \underline{37.91} \\
\midrule

\textbf{AR-ReasonSeg-7B (Ours)}
& \textbf{84.2}
& \textbf{77.6}
& \textbf{78.4}
& \textbf{69.2}
& \textbf{61.98}
& \textbf{54.26}
& \textbf{57.69}
& \textbf{46.79}
& \textbf{38.96}
& \textbf{42.31} \\

\bottomrule
\end{tabular*}
\endgroup
\caption{Results on the AR-LSS-9K test set. All scores are
reported as percentages. Bold numbers denote the best score in
each column, and underlined numbers denote the second-best.}
\label{tab:overall_results}
\end{table*}

\begin{figure*}[t]
    \centering
    \includegraphics[width=\textwidth]
    {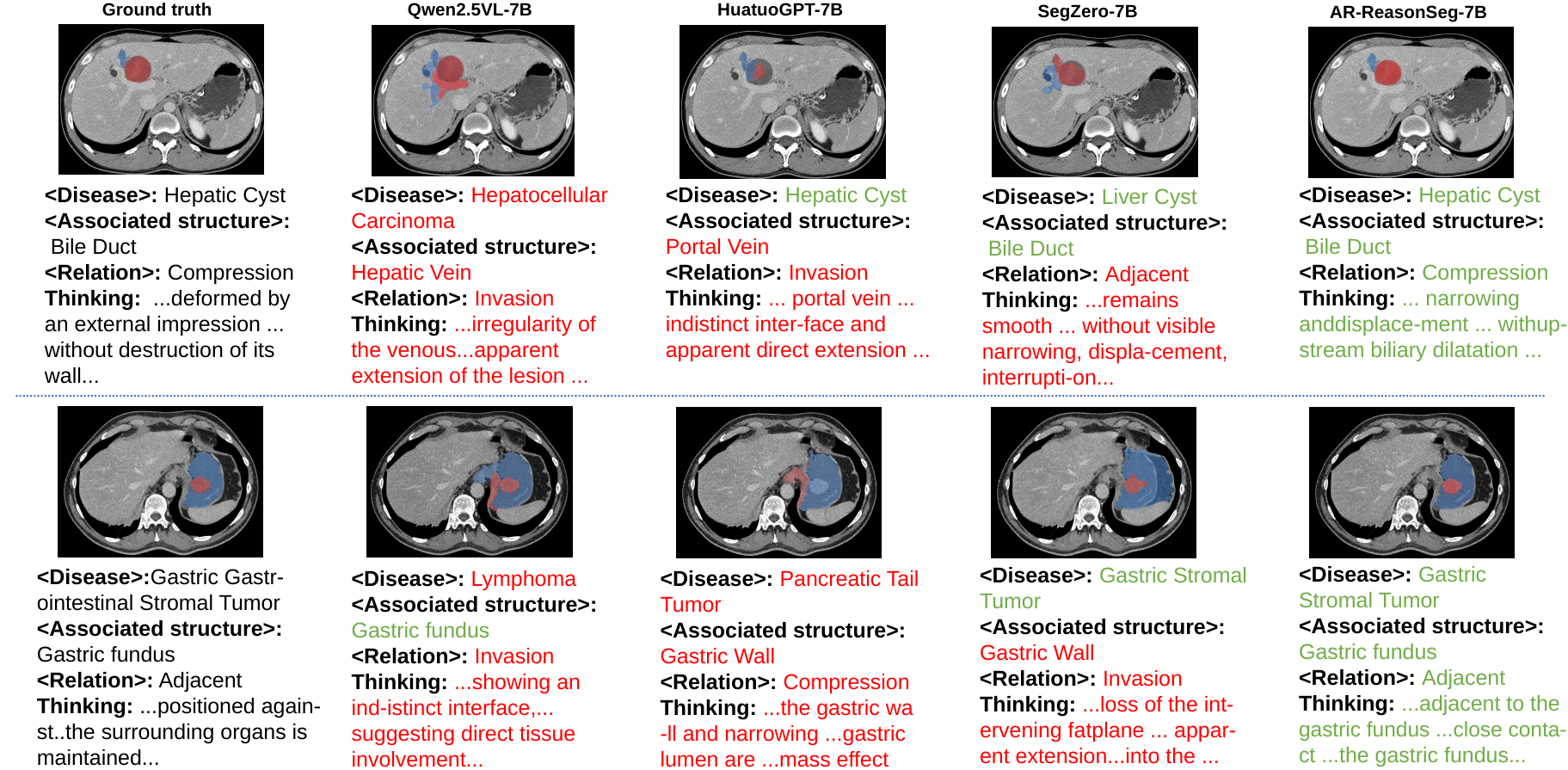}
    \caption{Qualitative comparison of Qwen2.5-VL-7B,
HuatuoGPT-7B, SegZero-7B, and AR-ReasonSeg on reasoning,
lesion-structure-relation prediction, and dual-target
segmentation. Red text denotes incorrect reasoning or
conclusions, whereas green text denotes correct reasoning and
conclusions.}
\label{fig:qualitative}
\end{figure*}

For each sample \(n\), we define a relation-spatial difficulty
score using the relation and spatial localization rewards:
\begin{equation}
d_n
=
1-
\frac{R_{\mathrm{rel},n}+R_{\mathrm{sp},n}}{2},
\end{equation}
where a larger \(d_n\) indicates poorer performance in
anatomical relation prediction or dual-target localization.
These two rewards directly reflect the main prediction and
localization objectives. After each rollout, the
sample index, relation category, and difficulty score are
inserted into the queue. Once the queue reaches its fixed
capacity, the oldest record is removed to keep the stored scores
consistent with current RRM.

Samples stored in the queue are resampled using the normalized
difficulty-aware weight:
\begin{equation}
\rho_n
=
\frac{
(d_n+\epsilon)^{\alpha} w_{c_n}
}{
\sum_{m\in\mathcal{Q}}
(d_m+\epsilon)^{\alpha} w_{c_m}
},
\end{equation}
where $\mathcal{Q}$ denotes the current queue, $d_n$ is the
difficulty score of sample $n$, and $w_{c_n}$ is the balancing
weight associated with its relation category $c_n$. The
parameter $\alpha$ controls the emphasis on difficult samples,
while $\epsilon$ ensures that every queued sample retains a
nonzero sampling weight. Selected
samples are mixed with uniformly sampled cases in subsequent
GRPO batches and reevaluated through fresh rollouts from the
current RRM. This strategy allocates additional policy updates
to difficult and under-represented cases while preserving broad
data coverage.

Overall, AR-ReasonSeg unifies anatomical relation reasoning and
dual-target segmentation by coupling lesion-structure reasoning
with target-specific spatial prompt generation. Through the joint
optimization of lesion-structure interaction reasoning and paired
spatial grounding within a modular reasoning-segmentation
architecture, AR-ReasonSeg enables accurate and interpretable
lesion-structure segmentation.

\section{Experiments}
\subsection{Experimental Settings}
\paragraph{Dataset and Metrics.}
We evaluate all methods on the proposed AR-LSS-9K dataset, using 8,125 samples for training and 1,000 held-out
samples for testing. We use relation-aware triplet accuracy
(R-Acc) to evaluate lesion-structure-relation prediction,
where a sample is counted as correct only when the primary
lesion, associated anatomical structure, and anatomical
relation are all correctly identified. For pixel-level
segmentation, we report Dice and IoU separately for the primary lesion and the associated
anatomical structure. We further report Pair-Dice and
Pair-IoU, defined as the sample-wise harmonic means of the
two target-specific scores and then averaged over the test
set.

\paragraph{Implementation Details.}
We adopt HuatuoGPT-Vision-7B-Qwen2.5VL~\cite{chen2024huatuogptvision}
and MedSAM2~\cite{ma2025medsam2} as default RRM and PMG,
respectively. PMG remains
frozen throughout training, while RRM is optimized using
ARSA-GRPO. AR-ReasonSeg is trained on 2 NVIDIA
A100-80GB GPUs with an initial learning rate of
$1\times10^{-6}$. We set $\lambda_{\mathrm{rel}}$,
$\lambda_{\mathrm{fmt}}$, and $\lambda_{\mathrm{sp}}$ to
0.5, 0.1, and 0.4, respectively. Within the spatial reward,
$\lambda_b$, $\lambda_p$, and $\sigma_p$ are set to 0.6,
0.4, and 0.1, respectively.

\subsection{Main Results on AR-LSS-9K Dataset}
For fair comparison, we evaluate all models under the
AR-ReasonSeg paradigm, using each candidate model as RRM
to predict the lesion-structure-relation triplet and generate two
bounding boxes and six role-specific points, while MedSAM2 is fixed
as PMG. All models receive the same standardized AR-LSS query
and follow the same structured output format. As shown in
Table~\ref{tab:overall_results}, AR-ReasonSeg achieves the best
overall performance across relation prediction and dual-target
segmentation metrics, surpassing the strongest competing results by
11.1, 5.95, and 4.40 points in R-Acc, Pair-Dice, and Pair-IoU,
respectively. AR-ReasonSeg consistently leads across relation
and dual-target segmentation metrics, validating the effectiveness of
ARSA-GRPO. Detailed results are provided in the
Appendix.

Figure~\ref{fig:qualitative} compares three representative
baselines with distinct model characteristics: the open-source
general-purpose MLLM Qwen2.5-VL-7B~\cite{bai2025qwen25vl},
the medically post-trained MLLM HuatuoGPT-Vision-7B
~\cite{chen2024huatuogptvision}, and the RL-based
grounding-specific model SegZero-7B~\cite{liu2025segzero}.
Qwen2.5-VL-7B often misidentifies the lesion and associated
structure, while HuatuoGPT-Vision-7B provides stronger medical
recognition but still confuses the associated structure and
anatomical relation. SegZero-7B produces more plausible spatial
localization, yet remains unreliable in distinguishing clinically
similar relations.
In contrast, AR-ReasonSeg consistently predicts the correct
lesion-structure-relation triplets and accurately delineates both
targets, demonstrating more coherent anatomical reasoning and
dual-target grounding. Additional qualitative results are provided in the
Appendix.

\subsection{Ablation Study}

\begin{table}[t]
\centering

\begingroup
\small
\setlength{\tabcolsep}{3.0pt}

\begin{tabular*}{\columnwidth}
{@{\extracolsep{\fill}}ccccc@{}}
\toprule
\multicolumn{3}{c}{Components}
& \multicolumn{2}{c}{Performance} \\
\cmidrule(lr){1-3}
\cmidrule(lr){4-5}
$R_{\mathrm{rel}}$
& $R_{\mathrm{sp}}$
& Resampling
& R-Acc$\uparrow$
& Pair-Dice$\uparrow$ \\
\midrule

&
\cmark
& \cmark
& 58.9
& 52.14 \\

\cmark
&
&\cmark
& 65.7
& 48.73 \\

\cmark
& \cmark
&
& \underline{66.1}
& \underline{55.21} \\

\cmark~(Binary)
& \cmark
& \cmark
& 64.6
& 54.36 \\

\cmark
& \cmark
& \cmark
& \textbf{69.2}
& \textbf{57.69} \\

\bottomrule
\end{tabular*}
\endgroup
\caption{Ablation study of the main components in ARSA-GRPO.}
\label{tab:arsa_ablation}
\end{table}

\begin{figure}[t]
\centering
\includegraphics[width=\columnwidth]{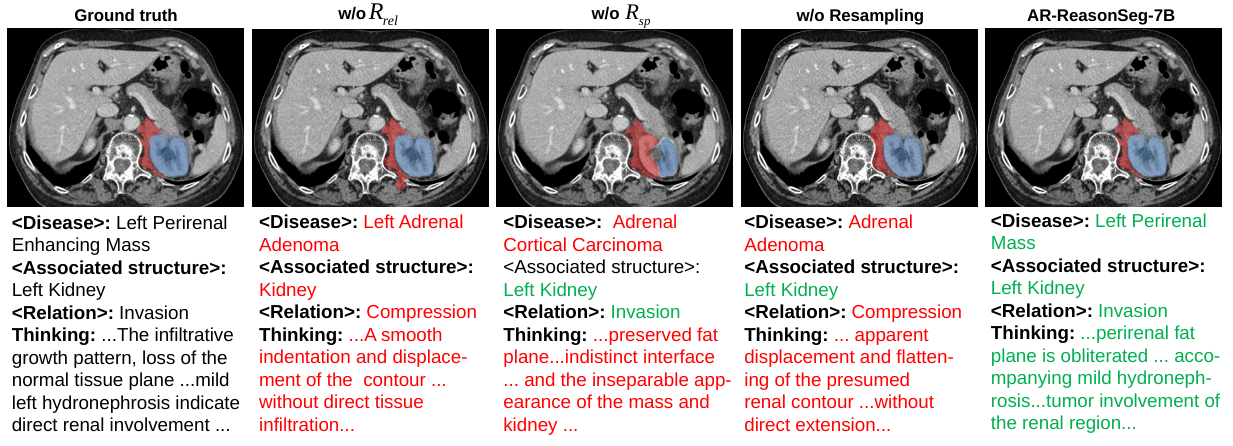}
\caption{Qualitative visualization of the ARSA-GRPO reward ablation.}
\label{fig:reward_ablation}
\end{figure}

\begin{table}[t]
\centering

\begingroup
\small
\begin{tabular*}{\columnwidth}{@{\extracolsep{\fill}}ccccc@{}}
\toprule
\multicolumn{2}{c}{Prompt Type}
& \multicolumn{3}{c}{Dice$\uparrow$} \\
\cmidrule(lr){1-2}
\cmidrule(lr){3-5}
Points & BBox & Lesion & Structure & Pair \\
\midrule
& \cmark & 60.32 & 46.84 & 51.98 \\
\cmark & & 54.87 & 50.19 & 51.76 \\
\cmark{} (Generic) & \cmark & \underline{60.78} & \underline{52.16} & \underline{55.77} \\
\cmark & \cmark & \textbf{61.98} & \textbf{54.26} & \textbf{57.69} \\
\bottomrule
\end{tabular*}
\endgroup

\caption{Effect of spatial prompt type on dual-target segmentation.}
\label{tab:prompt_type}
\end{table}

\begin{table}[t]
\centering

\begingroup
\small
\renewcommand{\arraystretch}{1.10}

\begin{tabular*}{\columnwidth}{
@{\hspace{6pt}}
l
@{\extracolsep{\fill}}
cc
@{\hspace{6pt}}
}
\toprule
Method
& Dice$\uparrow$
& HD95$\downarrow$ \\
\midrule

U-Net
& 76.85
& 39.70 \\

TransUNet
& 77.48
& 31.69 \\

Swin-Unet
& \underline{79.13}
& \underline{21.55} \\

AR-ReasonSeg
& \textbf{81.72}
& \textbf{18.64} \\

\bottomrule
\end{tabular*}
\endgroup
\caption{Single-target segmentation results on the Synapse
multi-organ CT dataset.}
\label{tab:single_target}
\end{table}

\paragraph{Effect of ARSA-GRPO Components.}
Table~\ref{tab:arsa_ablation} reports the quantitative results.
Removing $R_{\mathrm{rel}}$ reduces R-Acc from 69.2 to 58.9,
while the binary variant reaches only 64.6, confirming the benefit
of clinically graded relation rewards. Removing $R_{\mathrm{sp}}$
produces the lowest Pair-Dice of 48.73. Disabling resampling
reduces R-Acc and Pair-Dice to 66.1 and 55.21, respectively.
The full configuration achieves the best performance. As shown
in Fig.~\ref{fig:reward_ablation}, removing
$R_{\mathrm{rel}}$ causes relation and target recognition errors,
removing $R_{\mathrm{sp}}$ degrades dual-target localization, and
disabling resampling remains less effective on difficult cases.
In contrast, the full model correctly predicts the triplet and delineates both targets.

\paragraph{Effect of Spatial Prompt Type.}
We examine the complementary contributions of bounding
boxes and role-specific points while keeping RRM and
frozen PMG unchanged. In the points-only setting, each
target is represented by its three predicted role-specific
foreground points, whereas the box-only setting uses only
the predicted bounding box. As shown in Table~\ref{tab:prompt_type},
bounding boxes provide stronger coarse localization for the
primary lesion, while role-specific points are more effective
for associated anatomical structures that are often small,
elongated, or poorly represented by rectangular regions.
When paired with bounding boxes, our predicted role-specific
points yield better segmentation results than generic foreground
points. Combining both prompt types yields the best performance for
the two targets and their paired segmentation.

\paragraph{Results on Single-Target Segmentation.}
To evaluate the generalizability of AR-ReasonSeg beyond AR-LSS,
we adapt it to single-target segmentation on the Synapse
multi-organ CT dataset~\cite{chen2021transunet} under the standard
2D protocol. Each query specifies one anatomical target, for which
the model generates a corresponding mask. As
shown in Table~\ref{tab:single_target}, AR-ReasonSeg achieves
competitive results against representative
segmentation methods, demonstrating its applicability to
conventional single-target segmentation.

\section{Conclusion}

We introduce AR-LSS for jointly segmenting a primary lesion and
its associated anatomical structure while inferring their relation.
We construct AR-LSS-9K with pixel-level masks, relation labels,
and structured reasoning chains, and propose AR-ReasonSeg, which
couples relation reasoning with target-specific localization and
mask generation through ARSA-GRPO. Experiments demonstrate strong
relation prediction and joint segmentation, establishing a unified
framework for lesion-structure analysis in medical images.

\section*{Acknowledgments}
This work was supported by the National Natural Science Foundation of China (Grant No. 62602211), the Guangdong Basic and Applied Basic Research Foundation (Grant No. 2024A1515140109), and the Youth S\&T Talent Support Programme of the Guangdong Provincial Association for Science and Technology (Grant No. SKXRC2026779).

\nocite{*}
\bibliography{aaai2027}

\clearpage

\appendix

\section{More Details on the AR-LSS Benchmark}
\subsection{Dataset Construction Details}

\begin{figure}[t]
    \centering
    \includegraphics[
        width=\columnwidth,
        clip
    ]{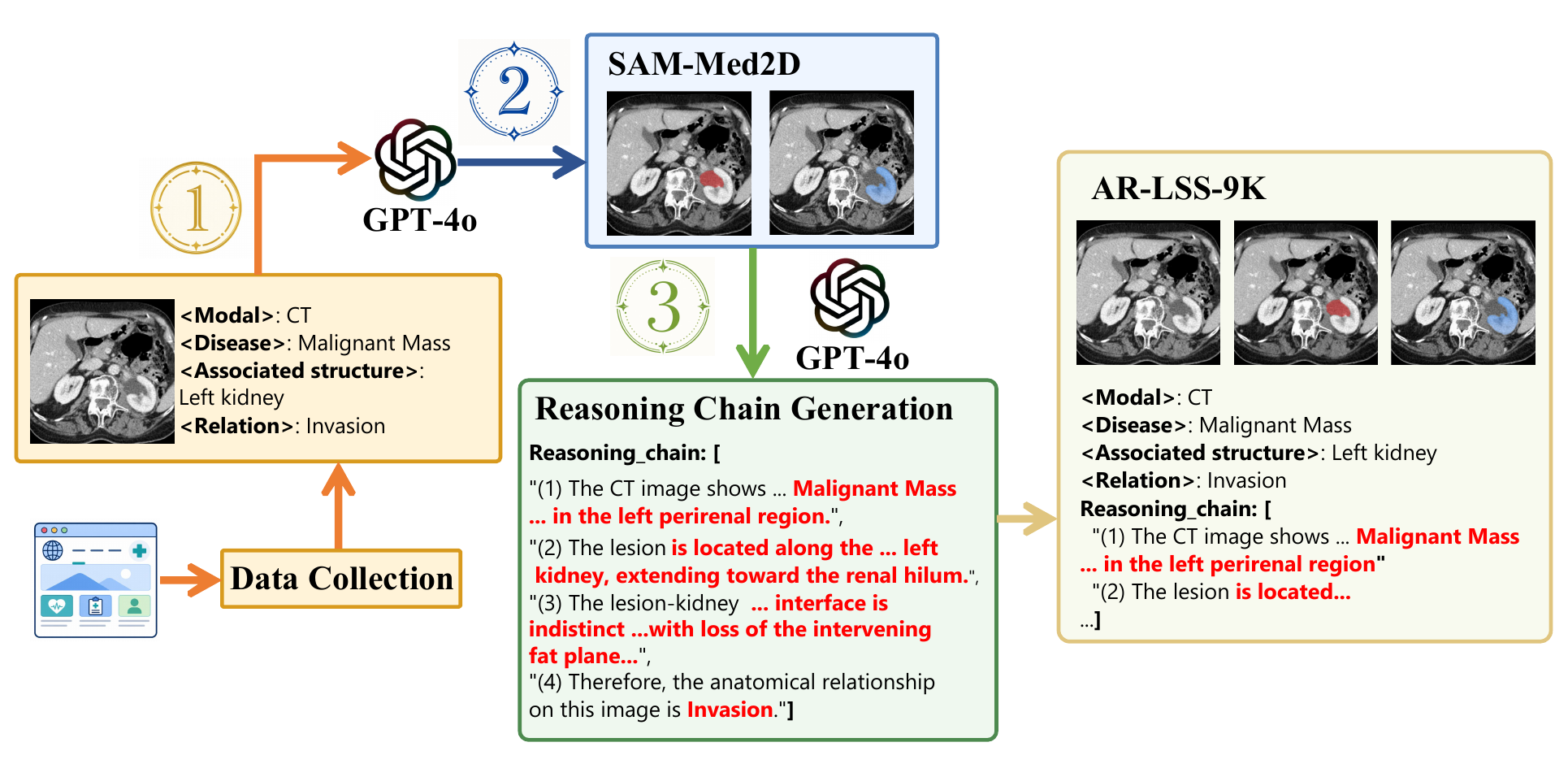}
    \caption{Overview of the AR-LSS-9K construction pipeline.
    Stage 1 collects and standardizes medical images and case
    metadata. Stage 2 generates and verifies paired pixel-level
    masks. Stage 3 constructs anatomical-relation reasoning
    chains to form AR-LSS-9K.}
    \label{fig:dataset}
\end{figure}

As illustrated in Figure~\ref{fig:dataset}, the construction of AR-LSS-9K
comprises three stages.

\subsubsection{Stage 1: Data Collection and Standardization.}
We source medical images from seven radiology education and clinical case platforms:
EURORAD\footnote{\url{https://www.eurorad.org/}},
Radiopaedia\footnote{\url{https://radiopaedia.org/}},
CTisus\footnote{\url{https://www.ctisus.com/}},
AuntMinnie\footnote{\url{https://www.auntminnie.com/}},
The Radiology Assistant\footnote{\url{https://radiologyassistant.nl/}},
LearningRadiology\footnote{\url{http://www.learningradiology.com/}},
and Radiology Masterclass\footnote{\url{https://www.radiologymasterclass.co.uk/}}.
Collectively, these platforms provide radiological case reports,
teaching files, imaging examples, and diagnostic descriptions
covering diverse diseases, anatomical regions, and imaging
manifestations. 

From these sources, we collect over 10K
candidate cases whose descriptions identify a primary lesion,
a clinically relevant associated anatomical structure, and their
anatomical relation. We consider five anatomical relations in this study.
\textit{Adjacent} denotes close anatomical contact between
the primary lesion and the associated structure without
evident deformation.
\textit{Invasion} indicates direct extension of the lesion
into the associated structure.
\textit{Compression} refers to lesion-induced deformation,
displacement, or narrowing of the associated structure
without direct invasion.
\textit{Nourishing} indicates that the associated vessel
provides blood supply to the primary lesion.
\textit{Unrelated} indicates that a clinically relevant
structure is identified as a potential site of lesion
involvement but exhibits no evident anatomical interaction.
The collected images cover CT and MRI and span ten
organ and anatomical categories. These categories represent
coarse-grained anatomical groupings that encompass lesions
arising in the corresponding organs and surrounding anatomical
regions. Images are standardized
according to their imaging modality, and each case is paired
with metadata recording the modality, primary lesion category,
associated anatomical structure category, and anatomical
relation.
\subsubsection{Stage 2: Mask Generation.}
To obtain pixel-level annotations for the primary lesion and
its associated anatomical structure, we adopt a semi-automatic
mask generation pipeline. For each case, GPT-4o takes the
original image and the corresponding case metadata as input to
identify the approximate locations of both targets. The
localization results are then provided to SAM-Med2D to produce
candidate masks. To improve annotation reliability, the
candidate masks are reviewed by two experienced physicians, and
annotations with incorrect target localization or inaccurate
boundaries are corrected or excluded. The verified masks are
retained as the final pixel-level annotations.

\label{app:dataset}

\subsubsection{Stage 3: Reasoning Chain Generation.}
To obtain structured anatomical-relation reasoning chains,
GPT-4o takes the original image, the verified masks, and the
corresponding case metadata as input. Each reasoning chain follows
a four-step structure:
\emph{(1) imaging modality and primary lesion identification;
(2) localization of the primary lesion and the associated
anatomical structure; (3) spatial-interaction analysis based on
imaging evidence; and (4) the final anatomical-relation
conclusion.}
This format connects clinical semantics, target localization
information, and relation labels, facilitating consistent and
interpretable annotations. The generated reasoning chains are
subsequently reviewed by experienced physicians. Samples with
missing steps, ambiguous descriptions, or conclusions
inconsistent with the annotated relation are corrected or
excluded.

\section{More Details on AR-ReasonSeg}
\subsection{Relation-Aware Point Prompt Construction}
\label{sec:supp_three_point}

To supervise the role-specific point prompts generated by RRM,
we construct three reference points
\(P_t^*=
\{p_t^{\mathrm{core},*},
p_t^{\mathrm{face},*},
p_t^{\mathrm{ext},*}\}\)
for each target \(t\in\{l,s\}\) during ARSA-GRPO training.
The core point represents a stable interior location, the face
point represents the side oriented toward the other target, and
the extent point provides complementary spatial coverage.

Let \(M_l,M_s\in\{0,1\}^{H\times W}\) denote the verified binary
masks of the primary lesion and associated anatomical structure,
respectively. We define the image coordinate domain as
\(\mathcal{X}=\{1,\ldots,H\}\times\{1,\ldots,W\}\), where
\(x=(u,v)\in\mathcal{X}\) denotes a pixel coordinate. For each
target \(t\in\{l,s\}\), \(\bar{t}\) denotes the other target, and
its foreground pixel set is defined as:
\begin{equation}
\Omega_t
=
\left\{
x\in\mathcal{X}
\mid
M_t(x)=1
\right\}.
\end{equation}

For a foreground pixel \(x\in\Omega_t\), its Euclidean distance
to the target boundary \(\partial\Omega_t\) is defined as:
\begin{equation}
D_t(x)
=
\min_{b\in\partial\Omega_t}
\|x-b\|_2.
\end{equation}
To avoid selecting unstable locations close to the boundary, we define a safe interior region as:
\begin{equation}
\widetilde{\Omega}_t
=
\left\{
x\in\Omega_t
\mid
D_t(x)\geq \rho D_t^{\max}
\right\},
\end{equation}
where
\(D_t^{\max}=\max_{x\in\Omega_t}D_t(x)\) and
\(\rho\in(0,1)\) controls the interior safety margin. In our experiments, \(\rho\) is set to \(0.2\).

\paragraph{Core Point.}
The core point represents the most stable interior location of
the target. Intuitively, it is the foreground pixel farthest
from the target boundary:
\begin{equation}
p_t^{\mathrm{core},*}
=
\arg\max_{x\in\Omega_t}
D_t(x).
\end{equation}
Because it lies deep inside the target, the core point is less
sensitive to boundary ambiguity and small annotation errors.

\begin{figure}[t]
    \centering
    \includegraphics[width=\columnwidth]{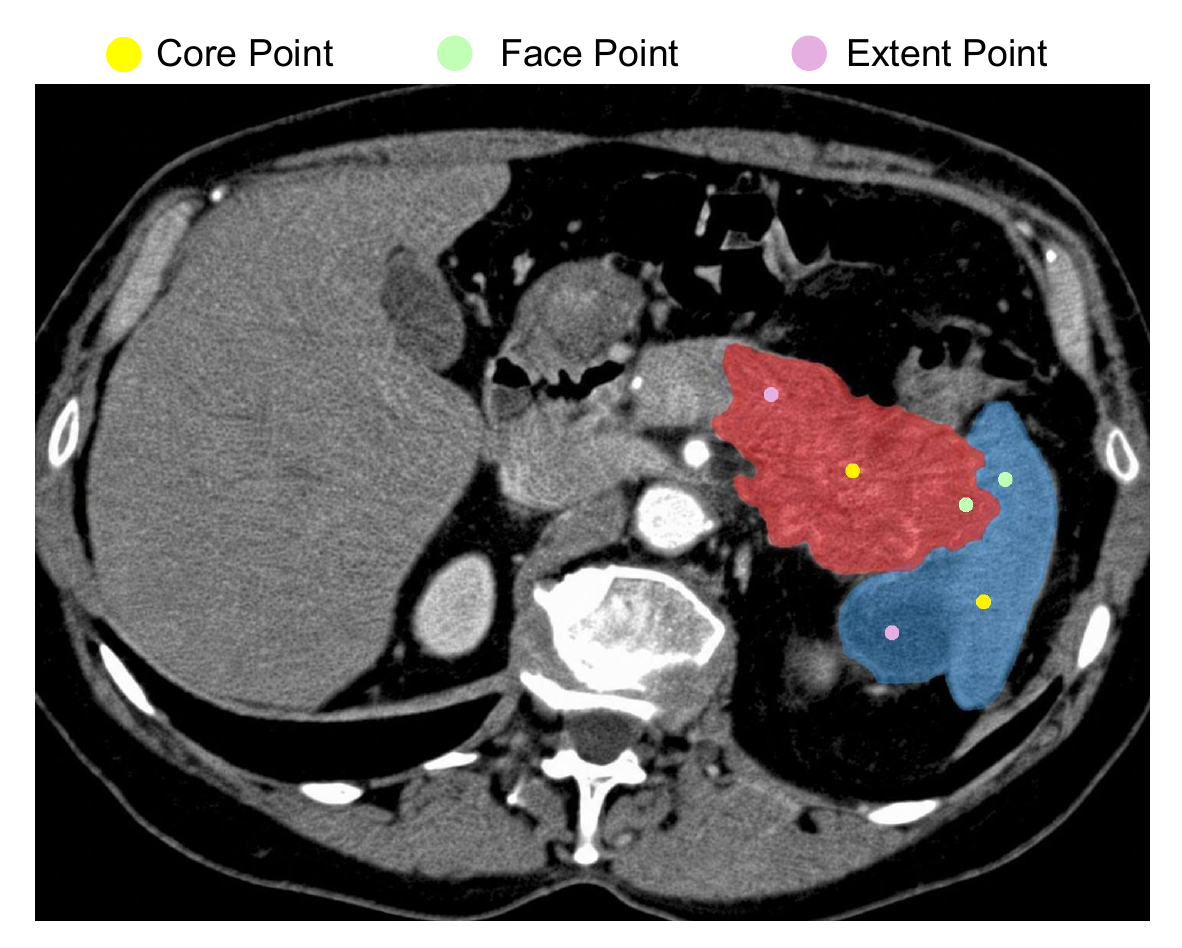}
    \caption{Schematic illustration of the spatial roles of the core,
face, and extent points for the primary lesion and its
associated anatomical structure.}
    \label{fig:three_point_visualization}
\end{figure}

\begin{figure}[t]
    \centering
    \includegraphics[width=\columnwidth]{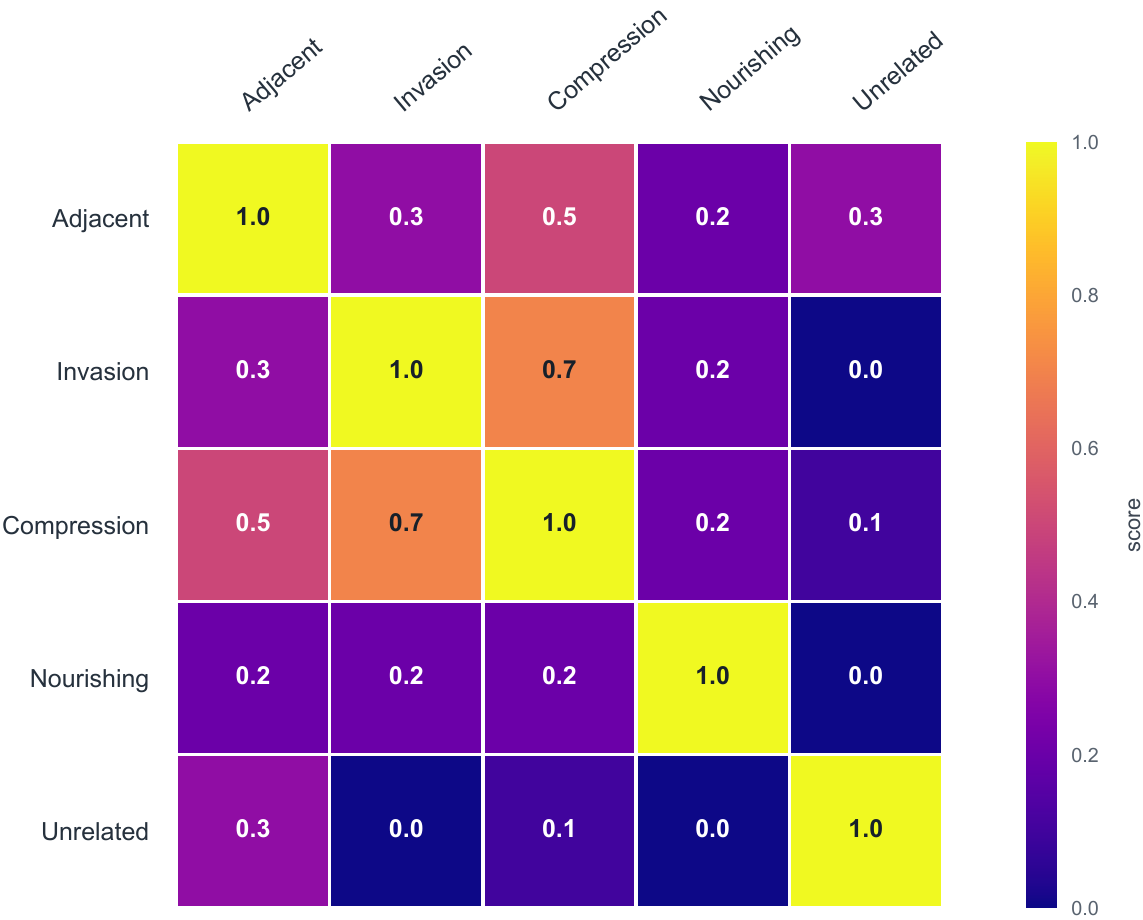}
    \caption{Clinically graded anatomical relation-similarity
    matrix used in ARSA-GRPO. Rows denote ground-truth relations,
    and columns denote predicted relations.}
    \label{fig:relation_matrix}
\end{figure}

\begin{table}[t]
\centering

\setlength{\tabcolsep}{2.5pt}
\renewcommand{\arraystretch}{1.05}

\resizebox{\columnwidth}{!}{
\begin{tabular}{lcccccccccc}
\toprule
Method
& \multicolumn{10}{c}{Categories (Pair-Dice$\uparrow$)} \\
\cmidrule(lr){2-11}
& Liv. & Kid. & Pan. & Hrt. & GI
& Air. & Lung & Neu. & Spl. & Art. \\
\midrule

Qwen2.5-VL-7B
& 42.21 & 41.15 & 41.50 & 42.70 & 40.02
& 39.50 & 42.58 & 41.92 & 42.09 & 41.58 \\

InternVL3-8B
& 29.44 & 30.93 & 30.55 & 31.94 & 30.96
& 30.37 & 31.12 & 33.05 & 30.72 & 31.85 \\

Lingshu-7B
& 37.63 & 37.30 & 37.46 & 38.86 & 37.22
& 36.27 & 40.37 & 40.60 & 35.70 & 34.92 \\

MedGemma-1.5-4B
& 33.66 & 36.44 & 37.63
& 34.13 & 34.98
& 32.41 & 38.89 & 33.15
& 37.00 & 35.76 \\

MedR1-2B
& 39.21 & 39.50 & 39.03 & 40.01 & 40.71
& 38.72 & 40.35 & 38.29 & 38.04 & 39.97 \\

HuatuoGPT-Vision-7B
& 45.54 & 44.94 & 45.86 & 44.49 & 46.27
& 44.65 & 44.86 & 45.36 & 42.80 & 44.08 \\

SegZero-7B
& 49.23 & 48.71
& 47.98 & 50.55
& 49.27 & 47.64
& 49.45 & 48.48
& 49.74 & 48.44 \\

LENS-3B
& 42.84 & 43.15 & 41.86
& 43.71 & 42.64 & 43.83
& 43.29 & 44.06
& 43.51 & 43.22 \\

MedReasoner-7B
& \underline{51.86}
& \underline{52.06}
& \underline{51.75}
& \underline{53.09}
& \underline{51.38}
& \underline{49.99}
& \underline{51.95}
& \underline{51.89}
& \underline{51.45}
& \underline{51.76} \\
\midrule

\textbf{AR-ReasonSeg-7B (Ours)}
& \textbf{58.06}
& \textbf{57.54}
& \textbf{57.75}
& \textbf{59.36}
& \textbf{56.98}
& \textbf{56.59}
& \textbf{58.11}
& \textbf{57.52}
& \textbf{56.39}
& \textbf{58.31} \\ 

\bottomrule
\end{tabular}
}
\caption{Category-wise Pair-Dice scores on the AR-LSS-9K test
set. All scores are reported as percentages. Pair-Dice is the
sample-wise harmonic mean of lesion Dice and structure Dice,
averaged within each anatomical category. Bold and underlined
values denote the best and second-best results, respectively.}
\label{tab:category_results}
\end{table}

\paragraph{Face Point.}
The face point is a stable interior location on the side of the
current target facing the other target. It therefore describes the
relative spatial direction between the primary lesion and
associated anatomical structure. We first define the Euclidean
distance from a candidate pixel to the other target as:
\begin{equation}
q_t(x)
=
\min_{y\in\Omega_{\bar{t}}}
\|x-y\|_2.
\end{equation}
Let
\(q_t^{\min}=\min_{x\in\widetilde{\Omega}_t}q_t(x)\).
The counterpart-facing candidate region is then defined as:
\begin{equation}
\mathcal{F}_t
=
\left\{
x\in\widetilde{\Omega}_t
\mid
q_t(x)\leq q_t^{\min}+\epsilon_f
\right\}
\setminus
\left\{
p_t^{\mathrm{core},*}
\right\},
\end{equation}
where \(\epsilon_f\geq0\) specifies a tolerance around the side
closest to the other target. The face point is selected as the
candidate farthest from the current target boundary:
\begin{equation}
p_t^{\mathrm{face},*}
=
\arg\max_{x\in\mathcal{F}_t}
D_t(x).
\end{equation}
This selection preserves the counterpart-facing orientation while
avoiding an unstable boundary location. The face point indicates
relative spatial orientation and does not necessarily imply direct
anatomical contact.

\begin{figure*}[t]
    \centering
    \includegraphics[width=\textwidth]{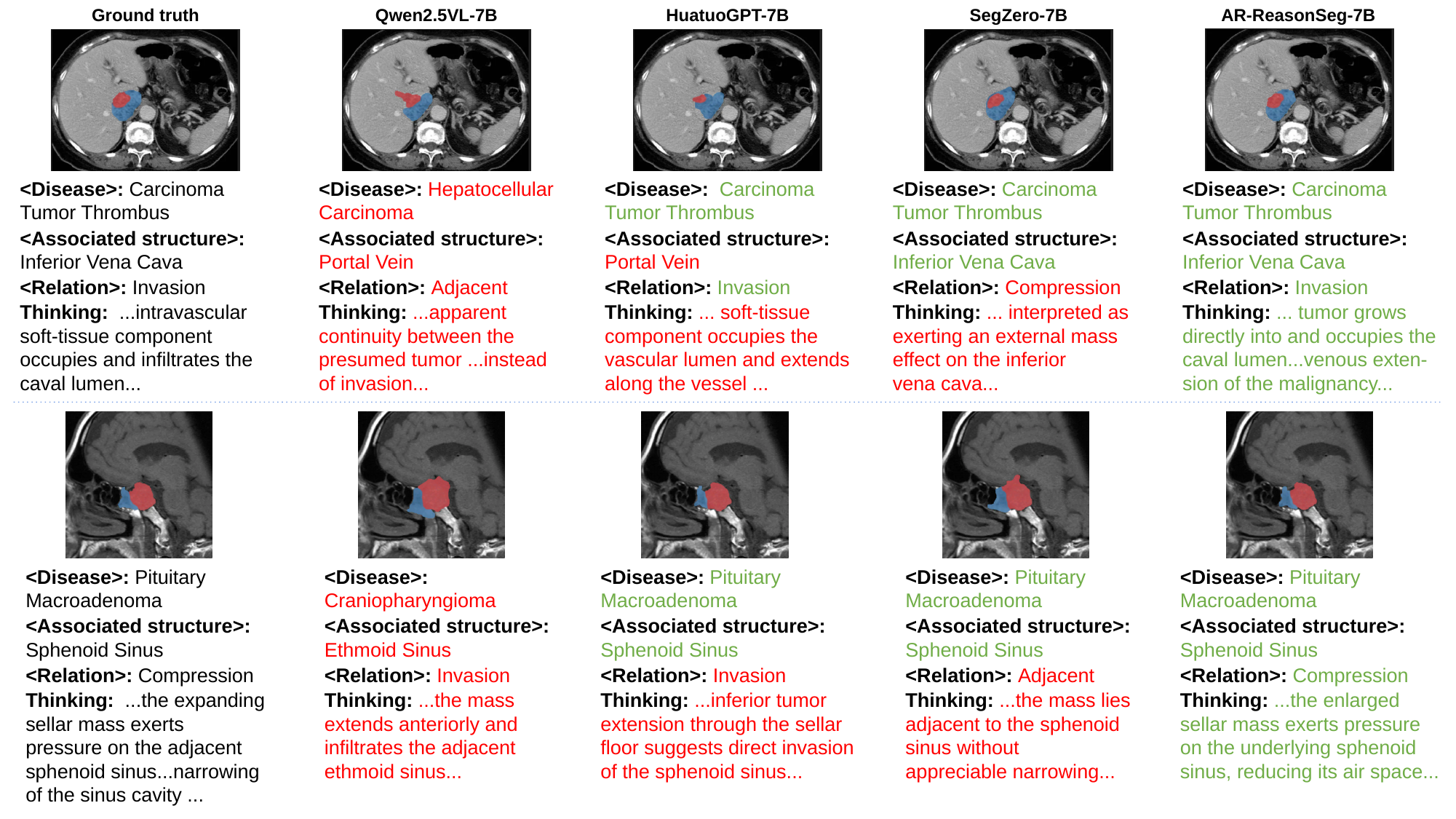}
    \caption{Additional qualitative comparisons of different
    methods on representative CT and MRI cases. Red and green
    text denote incorrect and correct predictions, respectively.}
    \label{fig:qualitative_ct_mri}
\end{figure*}

\paragraph{Extent Point.}
The extent point represents an additional interior region that is
not sufficiently covered by the core and face points. We first
exclude the two previously selected points from the safe interior
region:
\begin{equation}
\mathcal{E}_t
=
\widetilde{\Omega}_t
\setminus
\left\{
p_t^{\mathrm{core},*},
p_t^{\mathrm{face},*}
\right\}.
\end{equation}
Let \(d_{\Omega_t}(x,y)\) denote the geodesic distance between two
pixels along the target foreground. For each candidate
\(x\in\mathcal{E}_t\), we define:
\begin{equation}
h_t(x)
=
\min_{k\in\{\mathrm{core},\mathrm{face}\}}
d_{\Omega_t}
\left(
x,p_t^{k,*}
\right).
\end{equation}
The extent point is selected as:
\begin{equation}
p_t^{\mathrm{ext},*}
=
\arg\max_{x\in\mathcal{E}_t}
h_t(x).
\end{equation}
Maximizing the minimum geodesic distance to the first two points
places the extent point in a complementary target region. The
geodesic distance follows the target shape and is therefore
suitable for improving the spatial coverage of elongated or
irregular structures.

The resulting role-specific reference prompt is:
\begin{equation}
P_t^*
=
\left\{
p_t^{\mathrm{core},*},
p_t^{\mathrm{face},*},
p_t^{\mathrm{ext},*}
\right\},
\qquad
t\in\{l,s\}.
\end{equation}
During ARSA-GRPO training, the predicted points
\(\hat{P}_t\) are compared role-by-role with \(P_t^*\) through
the spatial localization reward. 
Figure~\ref{fig:three_point_visualization} schematically
illustrates the spatial roles of the core, face, and extent
points for the primary lesion and its associated anatomical
structure.

\begin{figure}[!t]
    \centering
    \includegraphics[width=\columnwidth]{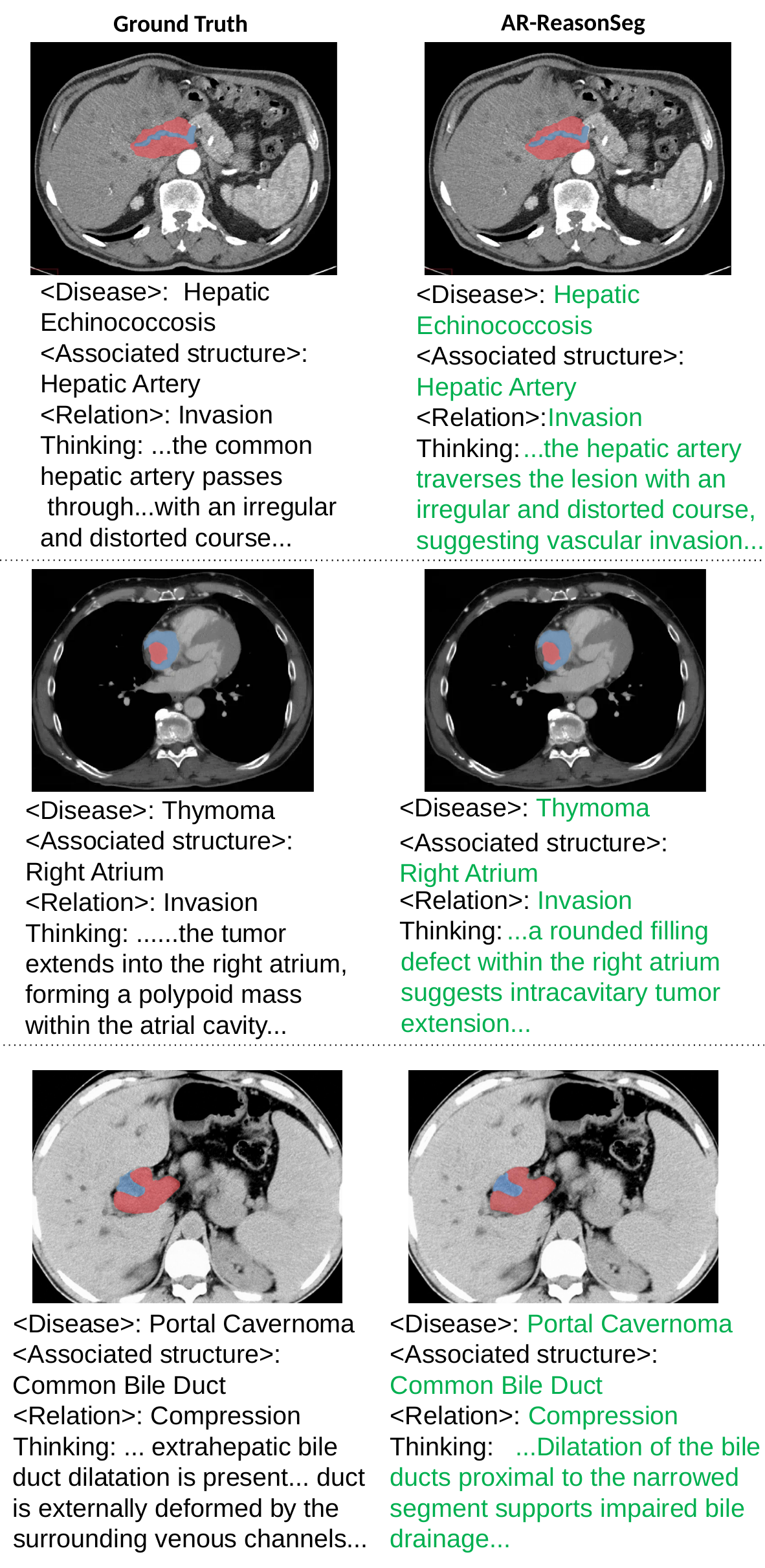}
    \caption{Qualitative visualization results of AR-ReasonSeg on CT images.}
    \label{fig:ct_visualization}
\end{figure}

\begin{figure}[!t]
    \centering
    \includegraphics[width=\columnwidth]{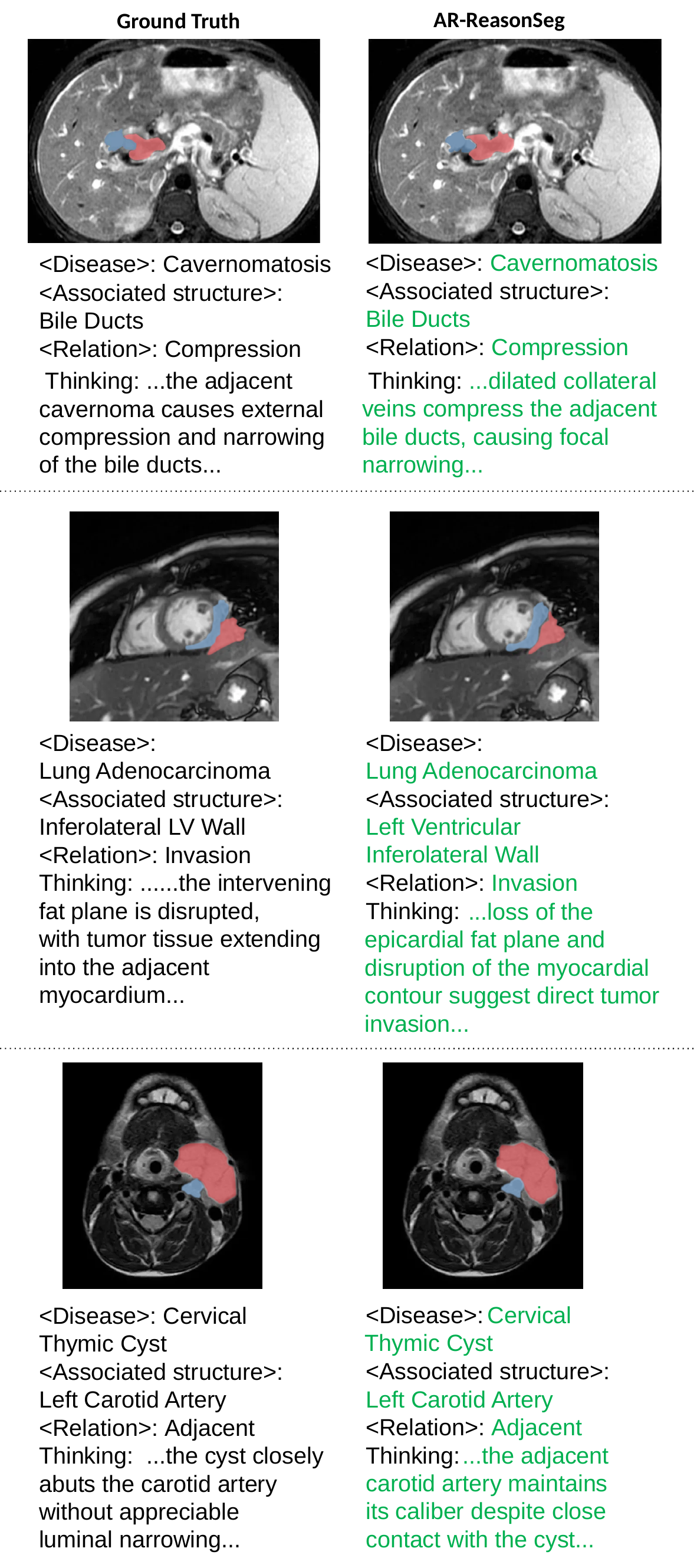}
    \caption{Qualitative visualization results of AR-ReasonSeg on MRI images.}
    \label{fig:mri_visualization}
\end{figure}

\subsection{Clinical Rationale for Relation Similarity Scoring}

Figure~\ref{fig:relation_matrix} presents the clinically graded
relation-similarity matrix used in ARSA-GRPO. The matrix is
constructed according to predefined radiological criteria
and reviewed by clinicians. These criteria include spatial
contact, tissue involvement, mechanical effect, vascular
association, and preservation of the intervening tissue
plane. For each relation combination, we assess the degree
of overlap in its imaging evidence and anatomical interaction
mechanism, and map this overlap to a discrete similarity
level. Relations supported by similar clinical evidence
receive higher scores, whereas anatomically contradictory
relations receive lower scores. The resulting values
therefore provide a systematic and clinically interpretable
measure of relation similarity rather than arbitrary manual
assignments. To evaluate the sensitivity of the relation
reward to matrix calibration, we reduce selected
off-diagonal similarity scores by 0.2 while preserving their
relative ordering. This perturbation decreases R-Acc from
69.2\% to 68.1\% and Pair-Dice from 57.69\% to 56.78\%,
supporting the original calibration of the relation-similarity
matrix.

\section{More Details on the AR-LSS Experiment}

\paragraph{Category-Wise Pair-Dice Results.}
Table~\ref{tab:category_results} reports the category-wise
Pair-Dice results under the same evaluation protocol.
AR-ReasonSeg achieves the best performance across all ten
anatomical categories, outperforming the strongest baseline,
MedReasoner-7B, by an average of 5.94 percentage points
across categories. The largest improvements are observed
for the airway, arteries, and the heart, with gains of 6.60,
6.55, and 6.27 percentage points, respectively.
Consistent gains across diverse organs and anatomical
structures demonstrate the effectiveness of AR-ReasonSeg
in dual-target segmentation across anatomical categories.

\paragraph{Qualitative Results.}

Figure~\ref{fig:qualitative_ct_mri} compares Qwen2.5-VL-7B,
HuatuoGPT-Vision-7B, SegZero-7B, and AR-ReasonSeg on
representative CT and MRI cases. Qwen2.5-VL-7B misidentifies
the lesion-structure pairs in both examples, while
HuatuoGPT-Vision-7B correctly recognizes the primary lesions
but confuses the associated structure or anatomical relation.
SegZero-7B achieves more plausible localization but remains
less reliable in distinguishing invasion, compression, and
adjacency. In both examples, the displayed AR-ReasonSeg
results agree with the ground-truth lesion-structure-relation
triplets and show close spatial correspondence with the
reference masks for both targets.

Figures~\ref{fig:ct_visualization} and~\ref{fig:mri_visualization}
present additional qualitative examples on CT and MRI,
respectively. The CT examples illustrate hepatic artery
invasion by hepatic echinococcosis, right atrial invasion by
thymoma, and common bile duct compression by portal cavernoma.
The MRI examples further illustrate bile duct
compression, invasion of the inferolateral left ventricular
wall by lung adenocarcinoma, and adjacency between a cervical
thymic cyst and the left carotid artery. In particular, the last example illustrates close contact between the cyst and the carotid artery without appreciable luminal narrowing, supporting an adjacency relation.
Together, these examples illustrate how anatomical evidence
supports relation discrimination and dual-target delineation
across different imaging modalities and anatomical regions.

\end{document}